\documentclass[letterpaper, 10 pt, conference]{ieeeconf}
\IEEEoverridecommandlockouts
\usepackage[T1]{fontenc}
\usepackage[utf8]{inputenc}
\usepackage{cite}
\usepackage{amsmath,amssymb,amsfonts,bm}
\usepackage{booktabs,multirow,array,colortbl}
\usepackage{algorithm}
\usepackage{algpseudocode}
\usepackage{graphicx}
\usepackage{xcolor}
\usepackage{microtype}
\AtBeginDocument{%
  \setlength{\abovedisplayskip}{3.5pt plus 1pt minus 1pt}%
  \setlength{\belowdisplayskip}{3.5pt plus 1pt minus 1pt}%
  \setlength{\abovedisplayshortskip}{2pt plus 1pt minus 1pt}%
  \setlength{\belowdisplayshortskip}{2pt plus 1pt minus 1pt}%
}
\usepackage[bookmarks=true,colorlinks=true,urlcolor=blue!55!black,citecolor=blue!55!black,linkcolor=blue!55!black]{hyperref}

\definecolor{smblue}{HTML}{133E6C}
\definecolor{smteal}{HTML}{2E9488}
\definecolor{smbg}{HTML}{EDF3F8}
\definecolor{subhdr}{HTML}{F1F5F9}
\hypersetup{urlcolor=smblue,citecolor=smblue,linkcolor=smblue}

\newcommand{\R}{\mathbb{R}}
\newcommand{\SO}{\texorpdfstring{\mathrm{SO}(3)}{SO(3)}}
\newcommand{\SE}{\texorpdfstring{\mathrm{SE}(3)}{SE(3)}}

\title{\LARGE \bf ShadowMimic: Structured Adaptation of Humanoid Motion\\Trackers via a Frozen Proprioceptive Predictor}

\author{Fangcheng Jin$^{1}$, Yuqi Wang$^{3}$, Xiaoze Yuan$^{3}$, Guodong Yang$^{1,2}$, Zhengtao Zhang$^{1}$, En Li$^{1,2}$,\\
Xinran Yu$^{2}$, Hongzheng Sun$^{1}$, Xiaolong Hui$^{3}$, Tianbo Yang$^{1}$, and Boqian Liu$^{4}$%
\thanks{This work has been submitted to the IEEE for possible publication. Copyright may be transferred without notice, after which this version may no longer be accessible. $^{1}$Institute of Automation, Chinese Academy of Sciences; $^{2}$School of Artificial Intelligence, University of Chinese Academy of Sciences; $^{3}$Beijing Zhongke Huiling Robot Technology Co., Ltd.; $^{4}$Beijing Institute of Technology, Beijing, China.}}

\begin{document}
\bstctlcite{IEEEexample:BSTcontrol}

\maketitle
\thispagestyle{empty}
\pagestyle{empty}

\begin{abstract}
World-model humanoid trackers can now train on a single GPU, yet their training transition models rely on privileged simulator states and cannot be applied directly to onboard IMU and encoder logs. We present \textbf{ShadowMimic}, which decouples the privileged training world model from an independently calibrated, frozen proprioceptive predictor reused across two timescales: lightweight online delay compensation and rollout-free fitting of a control-effective actuator surrogate from short onboard logs without motion capture or torque sensors. Using the fitted surrogate for offline policy fine-tuning in simulation, we study which dynamics errors matter for closed-loop control. On two contrasting simulated plants, structured physical surrogates yield higher closed-loop completion than learned residual MLPs despite higher one-step prediction error. Across six out-of-family plants, adaptation recovers the majority of the oracle completion gap in five actuator and inertial cases, with recovery strongest for actuator degradation and absent under low ground friction. Conditioning the training-time world model alone on one binary domain label approaches the benefit of joint world-model and critic conditioning without adding actor inputs. On a physical Unitree G1, blind fitting from unrelated dance logs enables one adapted policy to complete kicks under an unmodeled chest payload without safety stops while retaining unloaded execution. In separate alternating paired trials under severe leg-gain degradation, blind adaptation also lowers joint tracking error across all four pairs.
\end{abstract}

\section{INTRODUCTION}
\label{sec:intro}

Whole-body motion tracking converts agile human demonstrations---such as kicks, sharp turns, and dynamic transitions---into joint-target policies commanding low-level proportional-derivative (PD) servos~\cite{peng2018deepmimic,beyondmimic2025}. Model-free reinforcement learning (RL) trackers~\cite{peng2021amp,luo2023phc,he2024h2o,ji2024exbody2,he2025omnih2o,ze2025twist,li2026contactmimic} rely on asymmetric actor--critic training~\cite{pinto2018asymmetric} or distillation across large simulation budgets~\cite{schulman2017ppo,zakka2026mjlab}. Building on differentiable and model-based RL~\cite{xu2022shac,hafner2023dreamerv3,hansen2024tdmpc2}, recent humanoid trackers including \textsc{SuperMimic}~\cite{liao2026supermimic}, \textsc{InstantTrack}~\cite{dao2026instanttrack}, \textsc{BlinkMimic}~\cite{chen2026blinkmimic}, and \textsc{DynaMimic}~\cite{xing2026dynamimic} train on a single GPU by backpropagating through learned dynamics surrogates. Because training-time world models typically consume privileged simulator states and physical context unavailable on hardware, they cannot be applied directly to onboard IMU and encoder logs.

When deployed hardware exhibits actuation delay, stiffness loss, or unmodeled payloads, adaptation methods face practical trade-offs. Broad domain randomization (DR)~\cite{gu2024humanoidgym} trades nominal agility for worst-case robustness unless the mismatch prior is known in advance. History-based adapters~\cite{kumar2021rma,nahrendra2023dreamwaq,long2024him} and online system identification~\cite{yu2017uposi} condition policy execution online rather than exposing an explicit dynamics surrogate for offline policy retraining. Actuator networks~\cite{hwangbo2019actuator} and replay-based adapters---including \textsc{ASAP}~\cite{he2025asap}, \textsc{Contact-UAN}~\cite{fey2026contactuan}, and \textsc{HumanoidNDM}~\cite{chen2026humanoidndm}---align simulation to real data using motion capture, simulator replay, or neural residual dynamics, while \textsc{LocoWM}~\cite{zhao2026locowm} retains a frozen world model for online residual control. Meanwhile, objective mismatch between one-step prediction accuracy and closed-loop control performance is a well-documented phenomenon in model-based RL~\cite{lambert2020objective}.

When a frozen proprioceptive predictor $F_0$ is reused for blind adaptation---using only onboard IMU and encoder logs without motion capture or torque sensors---a central control question emerges: \emph{if we hold $F_0$ fixed and fit only its input command map from short, task-disjoint logs without simulator rollouts, which surrogate structure best improves closed-loop humanoid tracking under matched retraining budgets, and where does actuator-space adaptation break down?}

\begin{figure*}[t]
\centering
\includegraphics[width=0.97\textwidth]{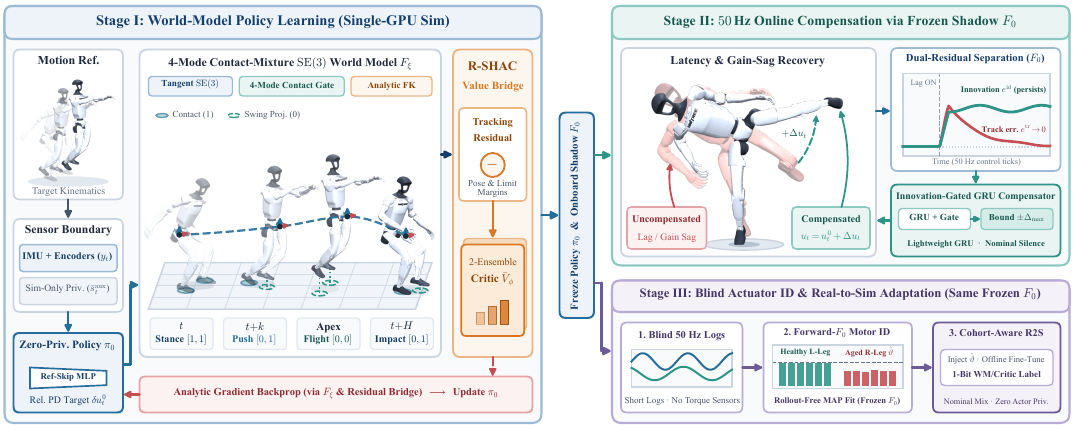}
\caption{\textbf{Overview of ShadowMimic.} Shared proprioceptive observations $y_t$ and relative PD deflections $\delta u_t{=}u_t{-}q_t$ decouple the privileged training world model $F_\xi$ (simulation only) from the independently calibrated, frozen $44$-D onboard predictor $F_0$. Frozen $F_0$ supports both lightweight $50$\,Hz online delay compensation and rollout-free fitting of a control-effective actuator surrogate for cohort-conditioned offline R2S fine-tuning.}
\label{fig:overview}
\end{figure*}

\textbf{ShadowMimic} separates the privileged training world model $F_\xi$, used only in simulation to train a zero-privilege tracker $\pi_0$, from an independently calibrated, frozen $44$-D proprioceptive predictor $F_0$ aligned on relative PD deflections $\delta u_t{=}u_t{-}q_t$ (Fig.~\ref{fig:overview}). Frozen $F_0$ supports both lightweight $50$\,Hz online delay compensation and rollout-free fitting of a low-dimensional, control-effective actuator surrogate for offline Real-to-Sim (R2S) policy fine-tuning. Our main contributions are:
\begin{enumerate}
    \item \textbf{Decoupled Frozen-$F_0$ Framework:} A proprioceptive $\SE$ motion tracker paired with a frozen onboard predictor $F_0$ for rollout-free actuator surrogate fitting from short logs and lightweight online delay compensation.
    \item \textbf{Surrogate Structure and Domain Conditioning:} Controlled comparisons showing that structured physical surrogates beat learned residual MLPs despite higher one-step error, backed by specificity controls and a world-model domain-label ablation.
    \item \textbf{Recovery Boundaries and Hardware Validation:} A three-regime out-of-family boundary study across actuator, inertial, and low-friction mismatch, corroborated on a Unitree G1 under an unmodeled chest payload and paired leg-gain degradation.
\end{enumerate}

\section{METHODOLOGY}
\label{sec:method}

\subsection{Problem Formulation and Sensor-Boundary Coordinates}
\label{subsec:dual_slice}

Consider a $D$-DoF humanoid ($D{=}21$ actuated joints) controlled at $\Delta t{=}20$\,ms ($50$\,Hz) atop a $500$\,Hz PD servo loop ($10$ inner substeps $i{=}0,\dots,9$). Given a reference motion $\mathcal{M}^{\mathrm{ref}}{=}\{m_t^{\mathrm{ref}}\}_{t=0}^T$, policy $\pi_\theta$ outputs normalized actions $a_t{\in}[-1,1]^D$ mapped via piecewise-affine joint-limit scaling $\mathcal{S}$ to nominal targets $u_t^0{=}\mathcal{S}(a_t)$. The actuation chain applies joint-limit clipping $\Pi_{\mathcal{U}}$, integer tick delay $\ell$, an effective actuator map $\mathcal{M}_\vartheta$, and torque-limited PD control:
\begin{equation}
\begin{aligned}
    u_t^{\mathrm{cmd}} &= \Pi_{\mathcal{U}}(u_t^0 + \Delta u_t^{\mathrm{raw}}), \\
    u_t^{\mathrm{plant}} &= \mathcal{M}_\vartheta(u_{t-\ell}^{\mathrm{cmd}}, q_t, \dot{q}_t), \\
    \tau_{t,i} &= \Pi_{[-\tau_{\max}, \tau_{\max}]}\!\big[K_p(u_t^{\mathrm{plant}} - q_{t,i}) - K_d \dot{q}_{t,i}\big].
\end{aligned}
\label{eq:pd_interface}
\end{equation}
Expressing control in relative PD spring deflections $\delta u_t \triangleq u_t^{\mathrm{cmd}}{-}q_t$ aligns nominal policy execution, online compensation ($\Delta u_t^{\mathrm{raw}}$), and offline surrogate fitting in one coordinate.

We partition the $93$-D simulator state $\bar{s}_t{=}[y_t^\top, (\bar{s}_t^{\mathrm{aux}})^\top]^\top$ around a $44$-D sensor-boundary proprioceptive slice:
\begin{equation}
    y_t = \big[\, s_\omega\,\omega_t^\top,\; g_t^\top,\; (q_t - q_{\mathrm{def}})^\top,\; s_{\dot{q}}\,\dot{q}_{t,\mathcal{V}}^\top \,\big]^\top \in \R^{44},
    \label{eq:dual_slice}
\end{equation}
where $\omega_t{\in}\R^3$ is IMU angular velocity, $g_t{=}{-}R_t^\top e_z{\in}S^2$ is projected gravity, $q_t{-}q_{\mathrm{def}}{\in}\R^{21}$ are joint offsets, $\dot{q}_{t,\mathcal{V}}{\in}\R^{17}$ excludes the four noisy parallel-ankle velocity channels, and $(s_\omega, s_{\dot{q}})$ are fixed observation scales listed in Table~\ref{tab:impl_details}. Auxiliary states $\bar{s}_t^{\mathrm{aux}}{\in}\R^{49}$, covering root pose, linear velocity, nine keybodies, foot states, and the four omitted ankle velocities, together with nominal domain context $c_t^{\mathrm{phys}}{\in}\R^{47}$, which encodes mass, CoM, friction, and nominal PD DR scales while excluding identified Stage-III profiles, condition only the simulation-time world model $F_\xi$ and critic $\bar{V}_\phi$. The deployed actor receives only the reference motion and onboard proprioception without global XY or root linear velocity, combining $104$-D step features $x_t$, an $8$-frame causal Conv1D proprioceptive history $P_t$, and future reference tokens $\mathcal{G}_t$ (Table~\ref{tab:impl_details}); offline identification additionally uses the issued joint targets $u_t^{\mathrm{cmd}}$.

\subsection{Stage I: Privileged $\SE$ World Model $F_\xi$ and R-SHAC}
\label{subsec:stage1}

To learn task-agnostic robot dynamics in simulation, the privileged transition model $F_\xi$ receives no motion reference. Factoring out planar position $(p_{x,t}, p_{y,t})$ and yaw $R_{\psi,t}{=}R_z(\psi_t)$ yields the heading-invariant state~\cite{zhou2019continuity}:
\[
    s_t^{\mathrm{inv}} = \big[p_{z,t},\; \mathrm{vec}_{6\mathrm{d}}(R_{\psi,t}^\top R_t),\; v_t^{\mathrm{loc}},\; \omega_t,\; q_t,\; \dot{q}_t\big] \in \R^{55}.
\]
Ingesting $(s_t^{\mathrm{inv}}, \delta u_t, u_{t-1}^{\mathrm{cmd}}{-}q_t, \hat{\tau}_t, c_t^{\mathrm{phys}})$, where $\hat{\tau}_t$ denotes simulated PD torque estimates used only during training, $F_\xi$ predicts binary foot-contact probabilities $(\hat{p}_{L,t}, \hat{p}_{R,t})$ and four mode-conditioned tangent-space increments $\tilde{\Delta}_t^{(\mathbf{c})}$ ($\mathbf{c}\in\{0,1\}^2$):
\begin{equation}
\begin{aligned}
    \Delta_t &= \mu_\Delta + \sigma_\Delta \odot \sum_{\mathbf{c}\in\{0,1\}^2} P_\xi(\mathbf{c})\,\tilde{\Delta}_t^{(\mathbf{c})}, \\
    P_\xi(\mathbf{c}) &= \prod_{i\in\{L,R\}}\hat{p}_{i,t}^{c_i}(1{-}\hat{p}_{i,t})^{1-c_i}.
\end{aligned}
\label{eq:contact_mix}
\end{equation}
Semi-implicit integration advances velocities, translates the root, updates orientation on $\SO$ via exponential mapping, and applies differentiable analytic forward kinematics (FK) to reconstruct exact link-length keybodies. $F_\xi$ is trained autoregressively over $K_{\mathrm{wm}}{=}16$ steps with $50\%$ sagittal mirroring.

The residual actor sums a bounded next-step reference skip with a learned residual $f_\theta(x_t,P_t,\mathcal{G}_t)$:
\begin{equation}
\begin{aligned}
    a_t = \mathrm{clip}_{[-1,1]}\!\Big(&\gamma_{\mathrm{skip}}\,\mathrm{clip}_{[-c_{\mathrm{ref}},c_{\mathrm{ref}}]}\big(\mathcal{S}^{-1}(q_{t+1}^{\mathrm{ref}})\big) \\
    &+ \tanh f_\theta(x_t,P_t,\mathcal{G}_t)\Big),
\end{aligned}
\label{eq:actor_skip}
\end{equation}
with skip gain $\gamma_{\mathrm{skip}}$ and bound $c_{\mathrm{ref}}$ listed in Table~\ref{tab:impl_details}.
To avoid gradient explosion and compounding rollout drift from long-horizon BPTT across stiff contacts, the actor truncates analytic backpropagation to $H{=}16$ imagined steps (discount $\gamma{=}0.99$, survival weights $\Gamma_k$) via a multi-endpoint $\lambda$-imagination SHAC objective~\cite{xu2022shac,hafner2023dreamerv3} ($\lambda_a{=}0.95$) plus smoothness and soft torque-margin penalties $\mathcal{L}_{\mathrm{s2r}}$:
\begin{equation}
\begin{aligned}
    \mathcal{L}_{\mathrm{SHAC}}(\theta) &= -\mathbb{E}\!\Big[(1{-}\lambda_a)\!\sum_{k=1}^{H-1}\!\lambda_a^{k-1}G_t^{(k)} \\
    &\qquad\quad + \lambda_a^{H-1}G_t^{(H)}\Big] + \mathcal{L}_{\mathrm{s2r}}, \\
    G_t^{(k)} &= \sum_{j=0}^{k-1}\Gamma_j\hat{r}_{t+j} + \Gamma_k\bar{V}_\phi(\hat{s}_{t+k}).
\end{aligned}
\label{eq:shac_obj}
\end{equation}
Our two-member critic ensemble $\bar{V}_\phi$ augments its latent embedding with an explicit $113$-D tracking-error vector $e_t^{\mathrm{res}}$ (joint, limit, keybody, and root errors plus analytic barriers), providing a direct gradient path (\textbf{R-SHAC}):
\[
    \frac{\partial \bar{V}_\phi}{\partial \hat{s}_{t+k}} \;\ni\; \frac{\partial \bar{V}_\phi}{\partial e_{t+k}^{\mathrm{res}}}\,\frac{\partial e_{t+k}^{\mathrm{res}}}{\partial \hat{s}_{t+k}}.
\]

\subsection{Stage II: Frozen Onboard Predictor $F_0$}
\label{subsec:stage2}

Distinct from $F_\xi$, we freeze the EMA Stage-I policy $\pi_0$ and independently calibrate a compact $44$-D proprioceptive predictor $F_0$ on nominal simulated dithered rollouts (Table~\ref{tab:impl_details}). Given a $3$-frame proprioceptive and deflection history $\mathcal{H}_t$ and deflection $d$,
\begin{equation}
\begin{aligned}
    \mathcal{F}_t(d) &\triangleq F_0(\mathcal{H}_t, y_t, d) \\
    &= \mathcal{P}_g\!\big[y_t + A(y_t)\,d + r_{\mathrm{mlp}}(\mathcal{H}_t, y_t, d)\big], \\
    \mathcal{H}_t &= \big(y_{t-3:t-1},\; \delta u_{t-3:t-1}^{\mathrm{cmd}}\big),
\end{aligned}
\label{eq:f0_arch}
\end{equation}
with state-conditioned impedance $A(y_t)$ and $S^2$ gravity projection $\mathcal{P}_g$.

\textbf{Lightweight Online Delay Compensation.}
As a lightweight online use of frozen $F_0$, issuing command $u_t^{\mathrm{cmd}}{=}u_t^0{+}\Delta u_t$ at tick $t$ yields dead-zone innovation and counterfactual error at tick $t{+}1$:
\begin{equation}
\begin{aligned}
    e_{t+1}^{\mathrm{id}} &= \mathcal{D}_\epsilon\!\big(y_{t+1} - \mathcal{F}_t(d_t^0{+}\Delta u_t)\big), \\
    e_{t+1}^{\mathrm{tr}} &= y_{t+1} - \mathcal{F}_t(d_t^0), \\
    \mathcal{D}_\epsilon(r) &= \mathrm{sign}(r)\max(|r|{-}\epsilon,\,0),
\end{aligned}
\label{eq:dual_res}
\end{equation}
where $d_t^0{=}u_t^0{-}q_t$. At the next tick, a lightweight GRU fuses $(\bar{y}_t, \delta u_{t-1}^{\mathrm{cmd}}, \bar{e}_t^{\mathrm{id}})$ with a $2$-step $F_0$ forecast (rolling buffered commands $u_{t-2:t-1}^{\mathrm{cmd}}$) to emit bounded corrections:
\begin{equation}
    \Delta u_t^{\mathrm{raw}} = s_{\mathrm{aw}}\tanh(k_g\,\eta_t)\,\Delta_{\max}\tanh C_\psi(\cdot),
    \label{eq:gru_comp}
\end{equation}
with gate slope $k_g$, bound $\Delta_{\max}$, EMA innovation trace $\eta_t$, and anti-windup scalar $s_{\mathrm{aw}}{\in}(0,1]$, trained via straight-through SVG~\cite{heess2015svg} (Table~\ref{tab:impl_details}).

\subsection{Stage III: Frozen-$F_0$ Surrogate Fitting and 1-Bit Cohort R2S}
\label{subsec:stage3}

When mismatch exceeds bounded online corrections around frozen $\pi_0$, Stage~III reuses the same frozen $F_0$ to fit a low-dimensional, \textbf{control-effective actuator surrogate} $u_t^{\mathrm{plant}}{=}q_t{+}d_t^{\mathrm{eff}}$ ($7D{=}147$ nominal coefficients plus integer lag $\ell$):
\begin{equation}
\begin{aligned}
    d_{tj}^{\mathrm{raw}} &= \alpha_j\mathcal{D}_{b_j}(u_{t-\ell,j}^{\mathrm{cmd}} {-} q_{tj} {+} \beta_j) \\
    &\quad - \Delta b_j^{\mathrm{d}}\dot{q}_{tj} - c_j\tanh(\dot{q}_{tj}/v_c), \\
    d_{tj}^{\mathrm{eff}} &= \mathrm{clip}\!\big(d_{tj}^{\mathrm{raw}},\, -C_{tj},\, C_{tj}\big), \\
    C_{tj} &= \max\!\Big(C_{\min},\, \bar{\delta}_{\mathrm{cap}}\rho_j\,\Pi_{[\eta_{\min},1]}\big(1 \\
    &\qquad\qquad\qquad - \kappa_j|\dot{q}_{tj}|/v_{\mathrm{nom}}\big)\Big),
\end{aligned}
\label{eq:aged_law}
\end{equation}
comprising per-joint effective gain $\alpha_j$, static bias $\beta_j$, added damping $\Delta b_j^{\mathrm{d}}$, Coulomb drag $c_j$, deadband $b_j$, speed droop $\kappa_j$, and deflection-cap scale $\rho_j$ (fixed constants $v_c, C_{\min}, \eta_{\min}, \bar{\delta}_{\mathrm{cap}}, v_{\mathrm{nom}}$ in Table~\ref{tab:impl_details}). Because the four omitted parallel-ankle velocities in~\eqref{eq:dual_slice} are zero-filled during fitting, their $4{\times}3{=}12$ velocity-dependent coefficients ($\Delta b^{\mathrm{d}}, c, \kappa$) receive zero data gradient and are held at zero by the nominal prior, leaving \textbf{135 data-active coefficients} (kept at $147$ for uniform simulator interface). The fitted coefficients describe the effective joint response over the logged motions rather than unique physical motor parameters: several physical changes, including inertial loads, can produce similar effective responses.

Given short, torque-sensor-free $50$\,Hz logs
\[
    \mathcal{D}_{\mathrm{log}} = \big\{(y_t,\, u_t^{\mathrm{cmd}},\, y_{t+1})\big\}_{t=1}^{N},
\]
Stage~III fits the command map on a GPU without simulator rollouts and adapts the policy offline as summarized in Algorithm~\ref{alg:stage3} (hyperparameters in Table~\ref{tab:impl_details}).

\begin{algorithm}[t]
\caption{Stage-III Frozen-$F_0$ ID and 1-Bit Cohort R2S}
\label{alg:stage3}
\footnotesize
\begin{algorithmic}[1]
\Require Frozen $\pi_0$, frozen $F_0$, $50$\,Hz log $\mathcal{D}_{\mathrm{log}}$
\Ensure Adapted zero-privilege policy $\pi_{\hat{\theta}}$
\State \textbf{Latency scan:} Sweep $\ell{\in}\{0,\dots,3\}$ with a fast gain proxy; accept $\ell^\star{>}0$ only if weighted MSE improves beyond threshold.
\State \textbf{Frozen-$F_0$ MAP fit:} Holding $F_0$ fixed at $\ell^\star$, minimize~\eqref{eq:map_id} via Adam using soft-clamp $d_t^{\mathrm{soft}}(\vartheta)$ to obtain $\hat{\vartheta}$.
\State \textbf{Open-loop check:} Roll $F_0$ open-loop ($H{=}K_{\mathrm{wm}}$, no resets) on held-out segments, re-forming deflections from predicted $q_t$ and logged $u_t^{\mathrm{cmd}}$.
\State \textbf{1-bit cohort R2S:} Inject hard-clipped~\eqref{eq:aged_law} with $\hat{\vartheta}$ (plus local DR) into sim, mix nominal envs, write $b_{\mathrm{coh}}{\in}\{0,1\}$ into the zero channel of $c_t^{\mathrm{phys}}$ for $(F_\xi,\bar{V}_\phi)$ only, and fine-tune R-SHAC from $\pi_0$ to yield $\pi_{\hat{\theta}}$.
\end{algorithmic}
\end{algorithm}

In Step~2, holding $F_0$ fixed, we minimize weighted next-step prediction error with a smooth $L_p$ soft-clamp (hard clipping~\eqref{eq:aged_law} is applied upon simulator injection) and quadratic nominal prior $\mathcal{R}(\vartheta)$:
\begin{equation}
\begin{aligned}
    &\hat{\vartheta} = \arg\min_{\vartheta\in\Theta}\Big(\tfrac{1}{N}\!\sum_{t=1}^{N}\!\big\|W^{\frac{1}{2}}\Delta y_{t+1}\big\|_2^2 + \lambda_p\mathcal{R}(\vartheta)\Big), \\
    &d_{tj}^{\mathrm{soft}} = d_{tj}^{\mathrm{raw}}\!\big(1{+}(d_{tj}^{\mathrm{raw}}/C_{tj})^p\big)^{-1/p}, \\
    &\Delta y_{t+1} = y_{t+1}^{[q,\dot{q}_{\mathcal{V}}]} - \big[\mathcal{F}_t(d_t^{\mathrm{soft}}(\vartheta))\big]^{[q,\dot{q}_{\mathcal{V}}]},
\end{aligned}
\label{eq:map_id}
\end{equation}
where $\Delta y_{t+1}$ is summed across the $21$ position and $17$ scaled-velocity channels in~\eqref{eq:dual_slice} and averaged over time, with candidate effective deflections $d_{t-3:t-1}^{\mathrm{soft}}(\vartheta)$ populating $\mathcal{H}_t$. $W$ weights positions by $1$ and scaled velocities ($s_{\dot{q}}\dot{q}$, $s_{\dot{q}}{=}0.05$) by $4\Delta t^2{=}1.6{\times}10^{-3}$ (equivalent to $4{\times}10^{-6}$ on raw $\dot{q}^2$, making the data loss position-dominated).

Before retraining, Step~3 provides an exploratory open-loop diagnostic over the imagination horizon $H{=}K_{\mathrm{wm}}$. In Step~4, because $c_t^{\mathrm{phys}}$ omits identified profiles, mixing nominal environments creates ambiguous transitions for $F_\xi$; writing one training-time-only binary domain label $b_{\mathrm{coh}}{\in}\{0,1\}$ into the unused zero channel of $c_t^{\mathrm{phys}}$ for the world model and critic resolves cohort ambiguity while leaving deployed actor inputs unchanged.

\section{EXPERIMENTS}
\label{sec:experiments}

We evaluate on the $21$-DoF Unitree G1 in \texttt{mjlab} MuJoCo-Warp~\cite{zakka2026mjlab}, standalone CPU MuJoCo~\cite{todorov2012mujoco}, and physical hardware, alongside embodiment-specific Stage-I retraining on a second custom $21$-DoF humanoid shown in the supplementary video. We partition $1{,}200$ \textsc{AMASS}~\cite{mahmood2019amass} clips into subject-disjoint \texttt{train600}, \texttt{val300}, and \texttt{test300} splits. Blind Stage-III fitting draws $64$ clips from \texttt{val300} totaling $76.8$\,s, which are split clip-wise into $32$ fitting clips and $32$ held-out clips of $38.4$\,s each, while the remaining $236$ clips, denoted \texttt{Untouched-236}, provide an additional held-out check. Unless noted, $\pm$ denotes standard deviation across three training seeds $\{42,43,44\}$. Completion rate (SR) measures full-clip execution without height or tilt termination, whereas return $R$, MPKPE, foot-contact F1, stance slip, and joint-limit violation rate (Viol) are averaged over executed frames.

\subsection{Nominal Tracking and Online Delay Compensation}
\label{subsec:stage1_stage2_exp}

Table~\ref{tab:stage1_main} compares Stage~I against reimplementations of five baselines across three seeds under one shared zero-privilege protocol, where global XY and root linear velocity are removed and environment dynamics and action scaling are held identical. At $6$k updates, ShadowMimic matches the top completion rate while achieving the highest tracking return, lowest MPKPE, best contact F1, and less than half the joint-limit violations of delay-matched \textsc{Blink}+Delay, with clip-paired bootstrap $p{<}10^{-3}$. It also leads on both unseen \textsc{LAFAN1-GMR}~\cite{harvey2020lafan1,araujo2025gmr} and \textsc{MoMask-500}~\cite{guo2024momask} benchmarks. Single-seed ablations under the DR test protocol confirm both components: removing the critic residual bridge drops \texttt{test300} DR return from $0.859$ to $0.801$, and collapsing the four-mode contact mixture reduces \textsc{LAFAN1} completion by $7.1$\,pp. All Stage-III experiments below start from a single seed-$42$ $8$k Stage-I base policy, whose nominal metrics appear in the Table~\ref{tab:stage1_main} footnote.

\textbf{Online Delay Compensation (Stage~II).}
Frozen $F_0$ calibrates in $3.6$\,min to $1.27^\circ$ nominal one-step joint RMSE, and the Stage-II GRU executes in $0.77$\,ms on CPU ONNX. As a lightweight online check in simulation, injecting $40$\,ms actuation delay on \texttt{test300} drops Stage~I alone to $88.9\%$ SR and delay-matched \textsc{Blink}+Delay to $81.1\%$. Adding Stage~II lifts three-seed completion by $+3.8$\,pp to $92.7{\pm}0.6\%$, while keeping nominal intervention at $0.20^\circ$ rms in simulation and on nominal hardware. Under $60$\,ms delay, removing $F_0$ while retaining raw-error gating drops three-seed completion by $6.5$\,pp, from $69.2\%$ to $62.7{\pm}2.6\%$. However, bounded online corrections offer little recovery under persistent severe mismatch, where severe torque lag shifts from $26.0\%$ to $24.0\%$ and asymmetric right-leg wear remains near $17\%$, motivating offline policy adaptation in Stage~III.

\begin{table}[t]
\caption{Zero-Privilege Stage-I Benchmark on \texttt{test300} and OOD \textsc{LAFAN1-GMR}/\textsc{MoMask-500} (Three Seeds; Bold = Best).}
\label{tab:stage1_main}
\centering
\scriptsize
\renewcommand{\arraystretch}{0.95}
\setlength{\tabcolsep}{1.8pt}
\begin{tabular}{l ccccc cc}
\toprule
& \multicolumn{5}{c}{\textbf{AMASS \texttt{test300} (Nominal)}} & \multicolumn{2}{c}{\textbf{OOD Return $R$ (F1)}} \\
\cmidrule(lr){2-6} \cmidrule(lr){7-8}
\textbf{Method} & \textbf{SR\%$\uparrow$} & \textbf{$R$$\uparrow$} & \textbf{MPK$\downarrow$} & \textbf{F1$\uparrow$} & \textbf{Viol$\downarrow$} & \textbf{GMR} & \textbf{MoMask} \\
\midrule
\textsc{SuperMimic}~\cite{liao2026supermimic} & $93.6$ & $.674$ & $6.25$ & $.785$ & $2.33$ & $.28(.54)$ & $.50(.49)$ \\
\textsc{InstantTrack}~\cite{dao2026instanttrack} & $93.8$ & $.172$ & $14.0$ & $.518$ & $34.8$ & $.05(.39)$ & $.12(.36)$ \\
\textsc{BlinkMimic}~\cite{chen2026blinkmimic} & $\mathbf{95.8}$ & $.812$ & $3.60$ & $.841$ & $2.36$ & $.35(.56)$ & $.59(.52)$ \\
\textsc{Blink}+Delay$^{\dagger}$ & $95.4$ & $.823$ & $3.43$ & $.849$ & $0.60$ & $.34(.56)$ & $.60(.53)$ \\
\textsc{Contact}-PPO~\cite{li2026contactmimic} & $94.2$ & $.787$ & $4.61$ & $.828$ & $2.67$ & $.30(.58)$ & $.61(.52)$ \\
\midrule
ShadowMimic ($2$k) & $95.0$ & $.840$ & $3.80$ & $.846$ & $\mathbf{0.24}$ & — & — \\
\rowcolor{smbg}
\textbf{ShadowMimic ($6$k)} & $95.4$ & $\mathbf{.868}$ & $\mathbf{3.38}$ & $\mathbf{.871}$ & $0.27$ & $\mathbf{.45}(\mathbf{.65})$ & $\mathbf{.67}(\mathbf{.59})$ \\
\bottomrule
\end{tabular}\par\vspace{1pt}
\parbox{\columnwidth}{\scriptsize MPK = MPKPE (cm), Viol in \%. $^{\dagger}$Matched $0$--$20$\,ms delay DR. ShadowMimic $6$k on DR evaluation: $.859$ $R$ (F1 $.872$); $2$k wall-clock $88$\,min vs.\ \textsc{Blink}+Delay $106$\,min. Stage-III uses a seed-$42$ $8$k base ($96.0\%$ SR, $.873$ $R$, $3.28$\,cm MPKPE).}
\end{table}

\begin{figure*}[t]
\centering
\includegraphics[width=0.97\textwidth]{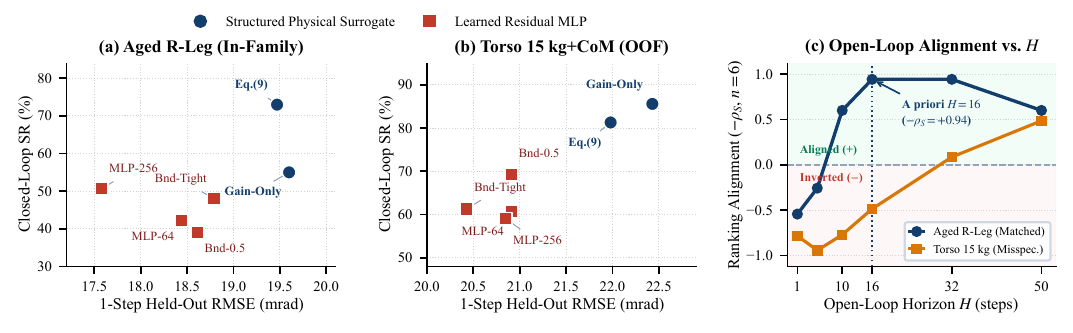}
\caption{\textbf{Prediction Error vs.\ Closed-Loop Completion Across Six Surrogates (Seed 42).} All six surrogates are fit on identical $38.4$\,s blind logs via frozen $F_0$ and retrained for $+500$ R-SHAC updates: (a)~on \texttt{aged\_asym\_right\_leg} and (b)~on misspecified \texttt{torso\_15kg\_com}, structured physical surrogates achieve higher closed-loop SR than learned residual MLPs despite higher $1$-step RMSE; (c)~exploratory open-loop ranking alignment ($-\rho_S$, $n{=}6$; higher is better) improves at $H{=}16$ under actuator wear ($+0.94$) but remains unaligned under torso loading ($-0.49$).}
\label{fig:complexity_horizon}
\end{figure*}

\subsection{Prediction Accuracy vs.\ Control Utility and Baselines}
\label{subsec:complexity}

A central finding of Fig.~\ref{fig:complexity_horizon}(a--b) and Table~\ref{tab:aged_main} is a sharp ranking reversal between one-step prediction fit and closed-loop completion. To isolate how surrogate structure drives adaptation under identical logs and budgets, we compare six surrogates fit on the same $38.4$\,s root-free blind logs, with $38.4$\,s held out, using identical frozen $F_0$ and $+500$-update seed-$42$ R-SHAC retraining. We evaluate on two contrasting plants: in-family asymmetric right-leg wear, \texttt{aged\_asym\_right\_leg} with $\alpha_R{=}0.60$, $\rho_R{=}0.55$, $\kappa_R{=}0.25$, and a structurally misspecified inertial payload, \texttt{oof\_payload\_torso\_15kg\_com} with $+15$\,kg torso mass and $+12$\,cm forward CoM shift. Our neural baselines are delta-action MLPs rather than full reproductions of \textsc{ASAP}~\cite{he2025asap}. They comprise two unbounded MLPs of width $2{\times}64$ ($\text{wd}{=}10^{-2}$) and $2{\times}256$ ($\text{wd}{=}10^{-4}$), plus two \textbf{Bounded-MLP} variants enforcing $B\tanh(z/B)$ at train and test time using either a uniform bound $B{=}0.5$\,rad or tight per-joint bounds $B_j$ matched to the $95$th-percentile magnitude of Eq.~\eqref{eq:aged_law} training corrections, as detailed in Table~\ref{tab:impl_details}.

On \texttt{aged\_asym}, \texttt{MLP-256} attains the lowest one-step RMSE yet trails Eq.~\eqref{eq:aged_law} by more than $20$\,pp on both \texttt{test300} and \texttt{Untouched-236}, and bounding residual magnitude fails to close this gap. On the misspecified torso payload in Fig.~\ref{fig:complexity_horizon}(b), both structured surrogates again outperform every tested MLP across both splits by $12$--$26$\,pp. Moreover, the simpler $21$-parameter Gain-Only map exceeds Eq.~\eqref{eq:aged_law} itself, reaching $80.1\%$ vs.\ $71.2\%$ on \texttt{Untouched-236}. Restricting the command map limits extrapolation error as policy updates shift the state distribution, whereas the nonlinear terms in~\eqref{eq:aged_law} help under asymmetric actuator wear.

\textbf{Exploratory Open-Loop Diagnostic ($H{=}16$, $n{=}6$).}
Fig.~\ref{fig:complexity_horizon}(c) plots ranking alignment $-\rho_S(\mathrm{RMSE}_H, \mathrm{SR})$ across open-loop horizons $H{\in}\{1,5,10,16,32,50\}$, where higher values indicate stronger agreement between lower error and higher SR. Under right-leg degradation, the $16$-step rollout aligns strongly with closed-loop ranking, placing Eq.~\eqref{eq:aged_law} ahead of Gain-Only and all MLPs; under torso loading, however, the same horizon inverts the ordering. With $n{=}6$ candidates, this diagnostic is retrospective and exploratory rather than a universal pre-deployment selector.

\textbf{CMA-ES and Matched PPO-FT.}
Table~\ref{tab:aged_main} compares blind $F_0$ fitting with black-box optimization and model-free RL fine-tuning. Open-loop CMA-ES on the same root-free logs requires simulator rollouts yet trails F0-Eq.~\eqref{eq:aged_law}, whereas privileged MS-CMA-ES scores higher only by relying on simulator root resets unavailable on hardware. Given $3\times$ more simulator steps, a matched \textsc{ContactMimic} PPO-FT baseline slightly edges out our mixed-cohort completion on \texttt{aged\_asym}, but suffers noticeably worse keybody tracking and higher joint-limit violations, including nominal $0.72\%$ vs.\ $0.22\%$. It also exhibits weaker $40$\,ms delay retention, dropping to $79.3\%$ vs.\ $90.7\%$ without Stage~II and $93.5\%$ three-seed mean with Stage~II.

\begin{table}[t]
\caption{Surrogate Complexity and Baselines on \texttt{aged\_asym\_right\_leg} (\texttt{test300} \& \texttt{Untouched-236}; Seed 42 Unless Noted).}
\label{tab:aged_main}
\centering
\scriptsize
\renewcommand{\arraystretch}{0.94}
\setlength{\tabcolsep}{1.3pt}
\begin{tabular}{l r c cc cccc}
\toprule
\textbf{Method} & \textbf{Params} & \textbf{Fit} & \textbf{H1} & \textbf{H16} & \textbf{SR\%} & \textbf{MPK} & \textbf{Viol} & \textbf{U-236} \\
\midrule
Frozen Stage~I & $0$ & — & $24.1$ & $83.9$ & $16.7$ & $5.60$ & $9.46$ & $7.2$ \\
Gen.\ Actuator DR & $0$ & — & — & — & $31.0$ & $5.04$ & $3.10$ & — \\
\textsc{PPO-FT}+Mix+1b$^{\ddagger}$ & $147$ & $0.7$\,s & $19.5$ & $53.5$ & $72.0$ & $6.05$ & $2.42$ & — \\
\midrule
Gain-Only (Blind) & $21$ & $0.4$\,s & $19.6$ & $62.8$ & $55.0$ & $4.74$ & $2.16$ & $37.7$ \\
Bounded-MLP Tight & $9{,}621$ & $2.1$\,s & $18.8$ & $77.0$ & $48.0$ & $4.88$ & $4.05$ & $29.2$ \\
Bounded-MLP $0.5$ & $9{,}621$ & $2.0$\,s & $18.6$ & $81.0$ & $39.0$ & $5.43$ & $3.66$ & $19.9$ \\
Unbounded MLP-64 & $9{,}621$ & $1.9$\,s & $18.4$ & $69.2$ & $42.3$ & $5.29$ & $3.92$ & $27.5$ \\
Unbounded MLP-256 & $87{,}573$ & $2.3$\,s & $\mathbf{17.6}$ & $68.2$ & $50.7$ & $5.30$ & $3.00$ & $35.6$ \\
Open-Loop CMA-ES & $147$ & sim & — & — & $66.0$ & $4.49$ & $1.58$ & — \\
\rowcolor{smbg}
\textbf{Ours: F0-Eq.(9) Pure} & $135^{\diamond}$ & $\mathbf{0.7}$\,\textbf{s} & $19.5$ & $\mathbf{53.5}$ & $\mathbf{72.0^{\ast}}$ & $\mathbf{4.18}$ & $\mathbf{1.20}$ & $\mathbf{61.4}$ \\
\rowcolor{smbg}
\textbf{Ours: Mix-30\%+1-bit} & $135^{\diamond}$ & $\mathbf{0.7}$\,\textbf{s} & $19.5$ & $\mathbf{53.5}$ & $69.0^{\ast}$ & $4.40$ & $1.51$ & — \\
\midrule
$^{\dagger}$MS-CMA-ES (Priv.) & $42$ & $32$\,s & — & — & $86.3$ & $3.98$ & $0.88$ & $82.6$ \\
\bottomrule
\end{tabular}\par\vspace{1pt}
\parbox{\columnwidth}{\scriptsize H1/H16: $1$- / $16$-step $q$-RMSE (mrad); MPK (cm); Viol (\%); U-236: \texttt{Untouched-236} SR. $^{\diamond}$Data-active coeffs.\ (Sec.~\ref{subsec:stage3}). $^{\ast}$3-seed mean (s42 Pure: $73.0\%$). $^{\ddagger}3\times$ sim steps. $^{\dagger}$Priv.\ root resets.}
\end{table}

\subsection{Three-Regime Out-of-Family Recovery Spectrum}
\label{subsec:spectrum}

\begin{figure*}[t]
\centering
\includegraphics[width=0.97\textwidth]{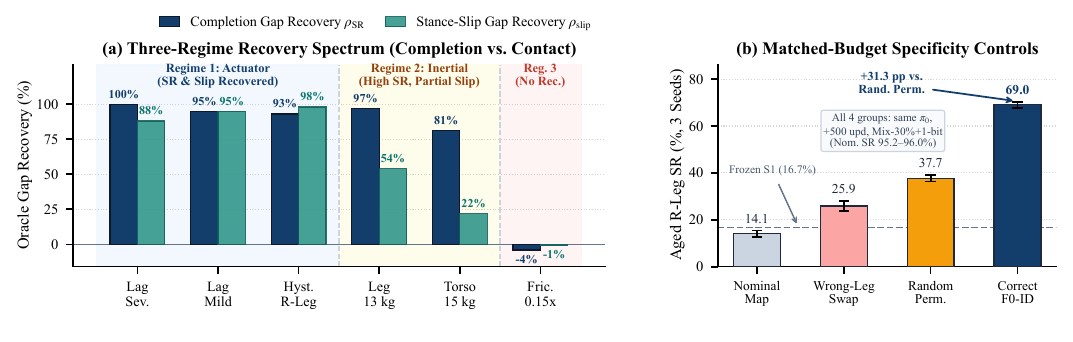}
\caption{\textbf{Three-Regime Gap Recovery and Matched-Budget Specificity Controls.} (a)~Signed oracle gap recovery for completion ($\rho_{\mathrm{SR}}$) vs.\ stance slip ($\rho_{\mathrm{slip}}$) across six out-of-family plants, exposing high completion but partial slip recovery on inertial loads and no recovery under $0.15\times$ ground friction; (b)~three-seed specificity controls on \texttt{aged\_asym\_right\_leg} under identical $\pi_0$, $+500$-update, $\pm 8\%$ DR, and Mix-$30\%$+1-bit settings, isolating localized identification ($69.0{\pm}1.2\%$) from extra retraining ($14.1\%$), mirrored wrong-leg swap ($25.9\%$), and equal-magnitude random permutation ($37.7\%$).}
\label{fig:spectrum_cohort}
\end{figure*}

Table~\ref{tab:spectrum} and Fig.~\ref{fig:spectrum_cohort}(a) evaluate six structurally out-of-family plants spanning $500$\,Hz torque lags, backlash hysteresis, heavy limb and torso inertial payloads, and low ground friction. Relative to an oracle policy trained with true target-plant parameters, we report signed completion gap recovery,
\[
    \rho_{\mathrm{SR}} = \frac{\mathrm{SR}_{\mathrm{ID}} - \mathrm{SR}_{\mathrm{S1}}}{\mathrm{SR}_{\mathrm{Or}} - \mathrm{SR}_{\mathrm{S1}}},
\]
matched-prefix stance-slip gap recovery $\rho_{\mathrm{slip}}$, and clip-paired $95\%$ bootstrap confidence intervals, which reflect clip-sampling uncertainty for a fixed policy.

\textbf{Actuator mismatch (Regime 1).} F0-ID approaches oracle completion and stance-slip recovery across torque lags and hysteresis, outperforming actuator DR and closely tracking Oracle on \texttt{Untouched-236} at $93.2\%$ vs.\ $93.6\%$. Gain-Only also remains competitive on these plants, as noted in Table~\ref{tab:spectrum}.

\textbf{Inertial payloads (Regime 2).} Both the $13$\,kg limb payload and the $15$\,kg torso-plus-CoM payload exhibit substantial completion recovery without a mass prior, whereas actuator DR collapses under torso loading. By contrast, a payload-aware Wide-Mass/CoM-DR baseline, trained with $+U[0,18]$\,kg mass and $\pm 14$\,cm CoM randomization, reaches $91.3\%$ on torso loading at the cost of a known payload prior and higher nominal MPKPE, which rises from $3.28$ to $3.64$\,cm. The torso case exposes an inherent physical boundary. Adjusting joint response halves postural error from $12.07$ to $6.15$\,cm, compared to $4.61$\,cm for Oracle, yet leaves simulated mass distribution and contact constraints unchanged, yielding strong completion recovery but only partial stance-slip recovery in Fig.~\ref{fig:spectrum_cohort}(a).

\textbf{Low ground friction (Regime 3).} Reducing foot--floor friction to $0.15\times$ directly caps tangential contact forces. Actuator-space fitting yields no detectable improvement in completion or slip, delineating a contact-level boundary outside this representation.

\begin{table}[t]
\caption{Three-Regime Out-of-Family Recovery Spectrum (\texttt{test300}, Seed-42 Clip-Paired $95\%$ Bootstrap CI for $\Delta\mathrm{SR}{=}\mathrm{F0\text{-}ID}{-}\mathrm{S1}$).}
\label{tab:spectrum}
\centering
\scriptsize
\renewcommand{\arraystretch}{0.95}
\setlength{\tabcolsep}{1.4pt}
\begin{tabular}{l ccccc cc}
\toprule
\textbf{OOF Plant} & \textbf{S1} & \textbf{DR$^{\dagger}$} & \textbf{F0-ID} & \textbf{Orac.} & \textbf{$\Delta$SR [95\% CI]} & \textbf{$\rho_{\mathrm{SR}}$} & \textbf{$\rho_{\mathrm{slip}}$} \\
\midrule
\multicolumn{8}{l}{\textit{\textbf{Regime 1: Actuator OOF (Near-Full Recovery)}}} \\
Torque Lag Sev.$^{\ast}$ & $26.1$ & $44.0$ & $\mathbf{94.2}$ & $94.1$ & $+68.1$ [$+62,+74$] & $100\%$ & $88\%$ \\
Torque Lag Mild & $59.0$ & $74.7$ & $\mathbf{93.3}$ & $95.0$ & $+34.3$ [$+29,+40$] & $95\%$ & $95\%$ \\
Hysteresis R-Leg & $62.3$ & $80.7$ & $\mathbf{93.0}$ & $95.3$ & $+30.7$ [$+25,+36$] & $93\%$ & $98\%$ \\
\midrule
\multicolumn{8}{l}{\textit{\textbf{Regime 2: Non-Actuator Inertial Payload (High SR, Partial Slip)}}} \\
R-Leg $13$\,kg & $46.0$ & $33.0$ & $\mathbf{93.7}$ & $95.3$ & $+47.7$ [$+42,+53$] & $97\%$ & $54\%$ \\
Torso $15$\,kg+CoM$^{\ast}$ & $19.3$ & $0.0^{\ddagger}$ & $\mathbf{81.3^{\S}}$ & $95.7$ & $+62.0$ [$+56,+68$] & $81\%$ & $22\%$ \\
\midrule
\multicolumn{8}{l}{\textit{\textbf{Regime 3: Low Ground Friction (No Detectable Recovery)}}} \\
Low Fric.\ ($0.15\times$) & $86.0$ & — & $85.7$ & $94.3$ & $-0.3$ [$-3,+3$] & $-4\%$ & $-1\%$ \\
\bottomrule
\end{tabular}\par\vspace{1pt}
\parbox{\columnwidth}{\scriptsize $^{\ast}$3-seed: Lag Sev.\ $94.2{\pm}0.5\%$ (Orac.\ $94.1{\pm}0.2\%$), Torso $81.4{\pm}1.0\%$ ($95.3{\pm}0.4\%$). $^{\S}$Gain-Only: $85.6{\pm}2.2\%$ (Torso), $92.2\%$ (Lag), $92.3\%$ (Hyst.). $^{\dagger}$Best act.\ DR; $^{\ddagger}$see text.}
\end{table}

\subsection{Domain Conditioning, Specificity Controls, and Log Robustness}
\label{subsec:causality_robustness}

\textbf{Training-Time Domain Conditioning ($2{\times}2$ Ablation).}
Although Pure F0-Eq.~\eqref{eq:aged_law} retains $95.4{\pm}0.2\%$ nominal SR after $+500$ updates on \texttt{aged\_asym} in Table~\ref{tab:aged_main}, explicitly mixing $30\%$ nominal environments during R2S helps preserve nominal behavior under stronger hardware shifts in Sec.~\ref{subsec:hardware}. Without a domain label, $30\%$ mixing degrades adapted completion to $34.9{\pm}4.7\%$ because $c_t^{\mathrm{phys}}$ omits the identified profile. Table~\ref{tab:cohort_1bit} disentangles providing one training-time-only binary domain label to the critic, the world model, or both, while adding zero actor inputs. Giving the label only to the critic adds $+2.2$\,pp, whereas giving it only to the world model adds $+27.7$\,pp, which accounts for $81\%$ of the $+34.1$\,pp joint gain alongside a $+4.2$\,pp interaction. A plausible explanation is that an unlabeled world model averages conflicting transitions across cohorts, corrupting imagined dynamics gradients in~\eqref{eq:shac_obj}, which a labeled critic alone cannot undo. A single-seed check on torso loading shows a consistent gain from $54.3\%$ to $76.3\%$, while maintaining $95.7\%$ nominal completion.

\begin{table}[t]
\caption{$2{\times}2$ Factorial Ablation of 1-Bit Domain Label (Mix-30\%, Zero Actor Privilege, Three Seeds; Aged SR / Nominal SR in \%).}
\label{tab:cohort_1bit}
\centering
\scriptsize
\renewcommand{\arraystretch}{1.02}
\setlength{\tabcolsep}{5.0pt}
\begin{tabular}{l cc}
\toprule
\textbf{Training-Time Label Target} & \textbf{Critic: No Label} & \textbf{Critic: 1-Bit Label} \\
\midrule
\textbf{World Model: No Label} & $34.9{\pm}4.7$ / $95.8$ & $37.1{\pm}1.9$ / $95.4$ \\
\rowcolor{smbg}
\textbf{World Model: 1-Bit Label} & $\mathbf{62.6{\pm}1.3}$ / $95.3$ & $\mathbf{69.0{\pm}1.2}$ / $95.2$ \\
\bottomrule
\end{tabular}\par\vspace{1pt}
\parbox{\columnwidth}{\scriptsize Pure F0-Eq.(9) without mixing: $72.0{\pm}1.0\%$ aged / $95.4{\pm}0.2\%$ nominal. Cross-OOF torso check (seed 42): No domain label $54.3\%$ $\to$ Both $76.3\%$ (nominal $95.7\%$).}
\end{table}

\textbf{Matched-Budget Specificity Controls.}
To verify that adaptation gains stem from localized log information rather than extra updates or generic perturbation magnitude, Fig.~\ref{fig:spectrum_cohort}(b) compares four three-seed policies trained from the same $\pi_0$ on \texttt{aged\_asym\_right\_leg}. All four share identical $+500$-update, $\pm 8\%$ DR, $30\%$ nominal mixing, and $1$-bit conditioning, differing only in the injected map: the correctly identified map, a left--right mirrored swap with identical perturbation magnitude and non-degenerate $1$-bit cohort, an equal-magnitude random joint permutation, or a nominal identity map. All four retain high nominal completion between $95.2\%$ and $96.0\%$. On the degraded plant, however, extra nominal retraining provides no recovery over frozen Stage~I. Both equal-magnitude wrong-leg and random-permutation controls trail the correctly identified map by over $30$\,pp, while incurring higher keybody error and $3$--$4\times$ more joint-limit violations, confirming that localized actuator-space information drives adaptation.

\textbf{Log-Length and Synthetic-Noise Robustness.}
Across $177{,}407$ quasi-static samples from $24$ real Unitree G1 logs, second-difference statistics measure low high-frequency variability, namely $\sigma_q{=}3{\times}10^{-5}$\,rad, $\sigma_{\dot{q}}{=}0.010$\,rad/s, $\sigma_\omega{=}0.0024$\,rad/s, and $\sigma_g{=}3{\times}10^{-5}$. We stress-test fitting under shortened $10$--$30$\,s logs, $\pm 0.01$\,rad zero-offset with slow IMU drift, and $1\times$ or $2\times$ synthetic noise tiers, where $1\times$ injects $\sigma_q{=}0.005$, $\sigma_{\dot{q}}{=}0.10$, $\sigma_\omega{=}0.03$, and $\sigma_g{=}0.02$. The fitted static bias $\beta$ absorbs the offset without destabilizing gain estimates: closed-loop SR remains within $70.0$--$73.7\%$ on \texttt{aged\_asym}, where MPKPE rises modestly from $4.18$\,cm clean to $4.73$--$5.02$\,cm, and within $93.7$--$94.3\%$ on \texttt{torque\_lag\_severe}.

\begin{figure*}[t]
\centering
\includegraphics[width=0.97\textwidth]{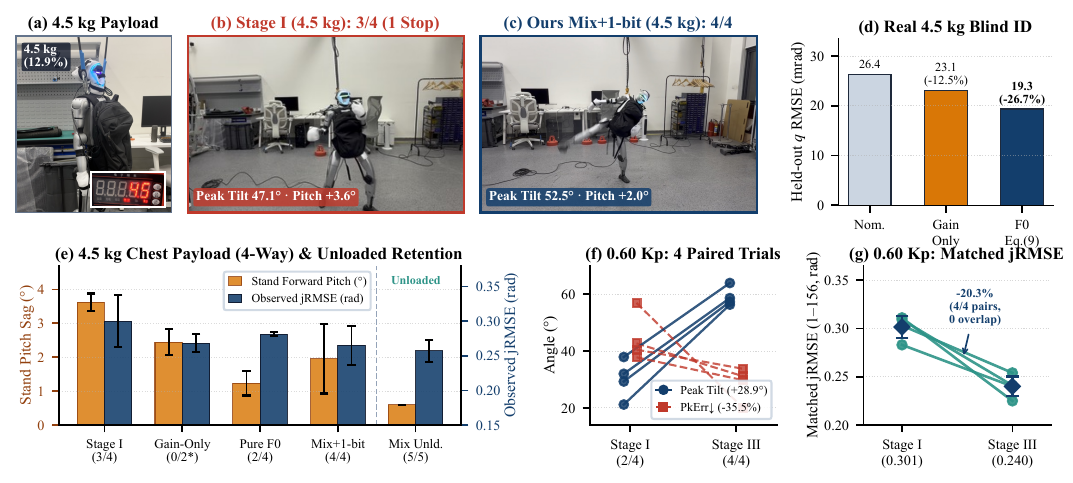}
\caption{\textbf{Hardware Evaluation on a Unitree G1 ($50$\,Hz Onboard Orin, Zero Mocap).} The $4.5$\,kg front payload experiment (a--e) uses unrelated dance and standing logs for fitting and stationary roundhouse kicks for evaluation; completion counts include every initiated kick, and the adapted weights are re-tested after unloading. A separate experiment (f--g) compares four alternating pairs at $60\%$ of nominal right-leg proportional gains; joint tracking errors are compared over the shared frames $1$--$156$.}
\label{fig:real_g1}
\end{figure*}

\subsection{Physical Hardware Validation}
\label{subsec:hardware}

\textbf{Deployment Setup.}
All $21$-DoF policies run onboard the Unitree G1's Jetson Orin via FP32 CUDA Graphs using only IMU and encoder feedback, achieving $5.0$--$5.3$\,ms median latency for Stage~I/III and $7.6$--$7.8$\,ms with Stage~II, with no $20$\,ms overruns. A $200$\,Hz CycloneDDS software safety monitor enforces proprioceptive capture-point and velocity guards that latch pure damping, setting $K_p{=}0$, upon balance escape or overspeed, distinct from hardware E-stops. During protected payload and degradation trials, an overhead gantry tether remains slack and any tether load or guard stop counts as failure, while CPU MuJoCo ONNX parity checks verify a maximum action discrepancy of $1.4{\times}10^{-6}$. Zero-shot Stage-I skills, including push recovery, roundhouse kicks, unseen \textsc{LAFAN1} dance, and untethered walking, together with a second custom $21$-DoF humanoid, are shown in the supplementary video.

\textbf{Real $4.5$\,kg Front Chest Payload.}
We mount a rigidified $4.5$\,kg copper-block backpack, amounting to $12.9\%$ of G1 mass, on the chest as shown in Fig.~\ref{fig:real_g1}(a). Because Stage~I triggered a pose-saturation stop during loaded walking, closed-loop evaluation uses stationary roundhouse kicks under slack gantry protection. To isolate identification data from the test motion, blind fitting uses only two Stage-I executions of an unrelated \textsc{LAFAN1} dance plus standing, totaling $36.7$\,s of balanced motion with zero kick frames. On held-out dance execution~2 in Fig.~\ref{fig:real_g1}(d), frozen-$F_0$ Eq.~\eqref{eq:aged_law} reduces joint prediction RMSE more than twice as much as Gain-Only. Fitting on both dance executions yields bilateral leg effective scales of $0.80$ and $0.79$, a waist scale of $0.69$, a maximum bias of $7.5^\circ$ on \texttt{left\_hip\_roll}, and one-tick lag, reflecting load-induced effective response shifts rather than true motor stiffness changes.

Table~\ref{tab:real_hardware} and Fig.~\ref{fig:real_g1}(b--e) report all initiated trials. Under the chest load, \textbf{F0+Mix-30\%+1-bit} completes every kick without safety stops, whereas base Stage~I trips once. Without switching weights, the same adapted policy then completes five consecutive unloaded kicks at up to $48^\circ$C, four of which were video-recorded with one incidental unused-cable detachment. Gain-Only attains the lowest early-prefix joint error yet trips overspeed and capture-point safety guards on both attempts, which prompted early termination for hardware safety. Pure F0-Eq.~\eqref{eq:aged_law} reduces standing sag most strongly, but still trips on half of the loaded kicks. Because load, motion, and small trial counts differ from simulation, we treat these results as feasibility evidence rather than a general hardware ranking.

\textbf{Controlled $0.60\,K_p$ Right-Leg Scaling.}
Across right-leg scaling at $1.00$, $0.75$, and $0.60\,K_p$, blind $F_0$ fitting tracks the monotonic effective gain reduction of $1.00$, $0.80$, and $0.55\times$, reducing held-out joint prediction RMSE by up to $23.7\%$. We run four alternating $0.60\,K_p$ AB pairs comparing Stage~I against Stage~III R2S at $47$--$55^\circ$C motor temperatures, shown in Table~\ref{tab:real_hardware} and Fig.~\ref{fig:real_g1}(f--g). Stage~III completes every trial without stops compared to half for Stage~I and brings peak kick tilt closer to the reference. It also lowers both peak tilt error and matched-prefix jRMSE over shared frames $1$--$156$ in every pair, with non-overlapping ranges of $[0.283,0.311]$ vs.\ $[0.225,0.254]$\,rad. With $n{=}4$ pairs, which yields a two-sided sign-test $p{=}0.125$, this demonstrates consistent directional improvement rather than statistical significance, and fixed A-then-B ordering does not completely rule out thermal order effects.

\begin{table}[t]
\caption{Physical Unitree G1 Closed-Loop Results ($50$\,Hz Onboard Orin, Roundhouse Kick; All Initiated Trials).}
\label{tab:real_hardware}
\centering
\scriptsize
\renewcommand{\arraystretch}{0.95}
\setlength{\tabcolsep}{1.5pt}
\resizebox{\columnwidth}{!}{%
\begin{tabular}{l c ccccc}
\toprule
\textbf{Controller} & \textbf{Succ.} & \textbf{Peak Tilt} & \textbf{PkErr$^\downarrow$} & \textbf{MnErr$^\downarrow$} & \textbf{jRMSE$_{\mathrm{156}/\mathrm{obs}}^\downarrow$} & \textbf{Pitch$_{\mathrm{st}}^\downarrow$} \\
\midrule
\multicolumn{7}{l}{\textit{\textbf{Real $4.5$\,kg Front Chest Payload (Kick-Disjoint Fit on Dance)}}} \\
Stage~I (Zero-Shot) & $3/4$ & $47.1^\circ$ & $29.4^\circ$ & $6.80^\circ$ & $.254/.300$ & $+3.62^\circ$ \\
Gain-Only ($21$p)$^{\dagger}$ & $0/2$ & — & — & $6.33^\circ$ & $\mathbf{.217}/.268$ & $+2.44^\circ$ \\
Pure F0-Eq.(9) & $2/4$ & $59.8^\circ$ & $21.0^\circ$ & $5.92^\circ$ & $.251/.281$ & $\mathbf{+1.23^\circ}$ \\
\rowcolor{smbg}
\textbf{F0+Mix-30\%+1-bit} & $\mathbf{4/4}$ & $52.5^\circ$ & $25.3^\circ$ & $\mathbf{5.66^\circ}$ & $.231/\mathbf{.265}$ & $+1.95^\circ$ \\
\textit{Same ckpt, Unloaded}$^{\ast}$ & $\mathbf{5/5}$ & $48.7^\circ$ & $23.4^\circ$ & $4.50^\circ$ & $.210/.257$ & $+0.60^\circ$ \\
\midrule
\multicolumn{7}{l}{\textit{\textbf{Controlled $0.60\,K_p$ Right-Leg Scaling (4 Alternating AB Pairs)}}} \\
Stage~I (A, $n{=}4$) & $2/4$ & $30.1{\pm}6.0^\circ$ & $44.5{\pm}7.4^\circ$ & $7.95^\circ$ & $.301/.336$ & — \\
\rowcolor{smbg}
\textbf{Stage~III R2S (B, $n{=}4$)} & $\mathbf{4/4}$ & $59.0{\pm}2.9^\circ$ & $\mathbf{28.7{\pm}5.2^\circ}$ & $\mathbf{6.19^\circ}$ & $\mathbf{.240/.272}$ & — \\
\bottomrule
\end{tabular}}\par\vspace{1pt}
\parbox{\columnwidth}{\scriptsize Means ($\pm$ SD) over initiated trials; Pk/MnErr = peak/mean tilt error; jRMSE$_{\mathrm{156}/\mathrm{obs}}$ = shared prefix ($1$--$156$) / observed until stop (rad); Pitch$_{\mathrm{st}}$ = standing pitch sag. $^{\dagger}$Early-stopped after $2$ guard trips. $^{\ast}$Unloaded check (see text).}
\end{table}

\section{LIMITATIONS AND CONCLUSION}
\label{sec:conclusion}

\textbf{Limitations.}
Actuator-space fitting yields limited stance-slip recovery under torso loading ($22\%$) and no detectable improvement under low ground friction ($0.15\times$). The $H{=}16$ open-loop diagnostic aligns with closed-loop ranking in the tested actuator case ($n{=}6$), but fails under inertial misspecification. Hardware evaluation covers one stationary kick with small sample sizes following a loaded-walking stop; Stage-III fine-tuning runs offline ($\sim 20$\,min), and Stage-I ablations use one seed.

\textbf{Conclusion.}
\textbf{ShadowMimic} decouples a privileged training world model from a frozen proprioceptive predictor $F_0$ to fit control-effective actuator surrogates from short onboard logs. Controlled comparisons show that structured physical maps outperform learned residual MLPs despite higher one-step prediction error, while conditioning the training world model on a single binary domain label mitigates mixed-domain degradation without adding actor inputs. Actuator-space adaptation recovers most tracking completion lost to actuator and inertial mismatch, while contact fidelity and low ground friction mark its physical boundaries. More broadly, decoupling a privileged training world model from a frozen sensor-boundary predictor offers a general interface for adapting single-GPU motion trackers from brief onboard logs.

\section*{APPENDIX}
\label{sec:appendix}

Table~\ref{tab:impl_details} summarizes the network architectures, reward weights, domain randomization ranges, and Stage-II/III hyperparameters referenced in Section~\ref{sec:method}.

\begin{table}[h!]
\caption{Implementation Details, Hyperparameters, and Bounds.}
\label{tab:impl_details}
\centering
\scriptsize
\renewcommand{\arraystretch}{0.96}
\setlength{\tabcolsep}{2.2pt}
\begin{tabular}{l l >{\raggedright\arraybackslash}p{5.7cm}}
\toprule
\textbf{Stg.} & \textbf{Component} & \textbf{Settings \& Bounds} \\
\midrule
\multirow{4}{*}{\textbf{S1}}
& Networks & Actor: $3{\times}768$ ResMLP, $8$-frame Conv1D ($128$-D); $F_\xi$: $4{\times}768$; $\bar{V}_\phi$: $2{\times}512$. \\
& Skip \& Obs. & $10$ tokens $\{1,2,3,5,8,12,18,25,35,50\}$; $\gamma_{\mathrm{skip}}{=}0.4$, $c_{\mathrm{ref}}{=}0.82$; $s_\omega{=}0.25$, $s_{\dot{q}}{=}0.05$. \\
& Horiz.\ \& Rew. & $K_{\mathrm{wm}}{=}16$, $H_{\mathrm{val}}{=}32$; root $0.5$, body $1.0$, rate $-0.1$, limit $-2.0$; $w_{\mathrm{smooth}}{=}0.002$, $w_\tau{=}0.01$ ($\tau{>}0.8\tau_{\max}$); term.\ $0.65$. \\
& Nominal DR & Delay $0$--$20$\,ms; CoM $\pm 2.5/5$\,cm; fric.\ $[0.3,1.2]$; $K_p/K_d$ $[0.85,1.15]$; yaw $\sigma{=}0.06$\,rad. \\
\midrule
\multirow{3}{*}{\textbf{S2}}
& Networks & $F_0$: $512/512/256$ MLP ($3.6$\,min calib.); GRU $256$-D + $512/256$ head ($21.7$\,min SVG). \\
& Compensator & Dead-zone $\epsilon{=}0.008$; gate slope $k_g{=}12$; bound $\Delta_{\max}{=}0.35$\,rad. \\
& SVG Cohorts & Delay $\le 40$\,ms; $[0.55,1.25]K_p$; bias $\le 0.06$\,rad; push $\le 1.2$\,m/s. \\
\midrule
\multirow{4}{*}{\textbf{S3}}
& Param.\ Bounds & $\alpha{\in}[0.3,1.4]$, $\beta{\in}[-0.15,0.15]$, $\Delta b^{\mathrm{d}}{\in}[0,0.06]$, $c,b{\in}[0,0.04]$, $\kappa{\in}[0,0.55]$, $\rho{\in}[0.32,1]$. \\
& Fixed Const. & $v_c{=}0.15$, $v_{\mathrm{nom}}{=}12$\,rad/s, $C_{\min}{=}0.05$, $\bar{\delta}_{\mathrm{cap}}{=}0.65$\,rad, $\eta_{\min}{=}0.2$, $p{=}8$. \\
& MAP Fitting & Lag thresh.\ $8\%$; $220$-step Adam ($\lambda_p{=}10^{-4}$, ${\sim}0.7$\,s). \\
& Cohort R2S & Local DR $\pm 8\%$; $30\%$ nom.\ mix; $+500$ upd.\ ($32.8$\,M steps, ${\sim}20$\,min); tight MLP bound $B_j{=}\mathrm{clip}(1.5\,q_{95}(|\delta u_{\mathrm{Eq.9},j}^{\mathrm{tr}}|),0.05,0.35)$\,rad. \\
\bottomrule
\end{tabular}
\end{table}

\bibliographystyle{IEEEtran}
\bibliography{references}

\end{document}